\documentclass[11pt]{article}

\usepackage[preprint]{acl}

\usepackage{times}
\usepackage{latexsym}
\usepackage[T1]{fontenc}
\usepackage[utf8]{inputenc}
\usepackage{microtype}
\usepackage{inconsolata}
\usepackage{graphicx}
\usepackage{subcaption}
\usepackage{booktabs}
\usepackage{pifont}
\usepackage{amssymb}
\usepackage{amsmath}
\usepackage{xspace}
\usepackage{array}
\usepackage{url}
\usepackage{xcolor}
\usepackage{tikz}
\usepackage{fontawesome5}
\usetikzlibrary{arrows.meta,fit,shapes.geometric}
\usepackage{listings}
\usepackage{colortbl}
\usepackage{placeins}
\usepackage{enumitem}
\setlist[itemize]{leftmargin=*,topsep=2pt,partopsep=0pt,itemsep=0pt,parsep=1pt}
\definecolor{hData}{HTML}{DDE2F1}\definecolor{gData}{HTML}{EEF1F8}
\definecolor{hDisc}{HTML}{EEDDE6}\definecolor{gDisc}{HTML}{F7EEF2}
\definecolor{hComp}{HTML}{F3E8D0}\definecolor{gComp}{HTML}{FAF6EE}
\definecolor{hTrain}{HTML}{DFEBE5}\definecolor{gTrain}{HTML}{EFF5F2}

\definecolor{codebg}{gray}{0.95}
\definecolor{codekw}{RGB}{0,0,160}
\definecolor{codestr}{RGB}{160,30,30}
\definecolor{codecom}{gray}{0.45}
\lstdefinestyle{cli}{
  language=bash,
  morekeywords={generate_variants,filter_variants,split_variants,discover,select_kstar,compute_cfs,patch,train,train_probes},
}

\newcommand{\toolname}{CIMA\xspace}

\newcommand{\yes}{\ding{51}}
\newcommand{\no}{\ding{55}}
\newcommand{\some}{$\circ$}

\title{\raisebox{-0.18\height}{\includegraphics[height=1.5em]{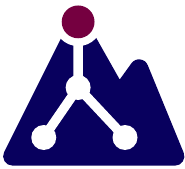}}~\toolname: A Toolkit for Circuit Investigation and Model Analysis}

\author{Nura Aljaafari$^{1}$, ~ Andr\'{e} Freitas$^{1,2}$ \\
  $^{1}$ Department of Computer Science, University of Manchester, United Kingdom\\
  $^{2}$ Idiap Research Institute, Switzerland\\
  \texttt{\{firstname.lastname\}@manchester.ac.uk}\\
  \href{https://github.com/nura-j/cima}{
    \includegraphics[height=2.5ex]{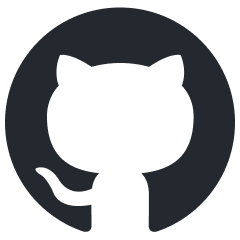}
    \hspace{0.3em}\texttt{github.com/nura-j/cima}
  }
  \href{https://youtu.be/}{
    \includegraphics[height=2.5ex]{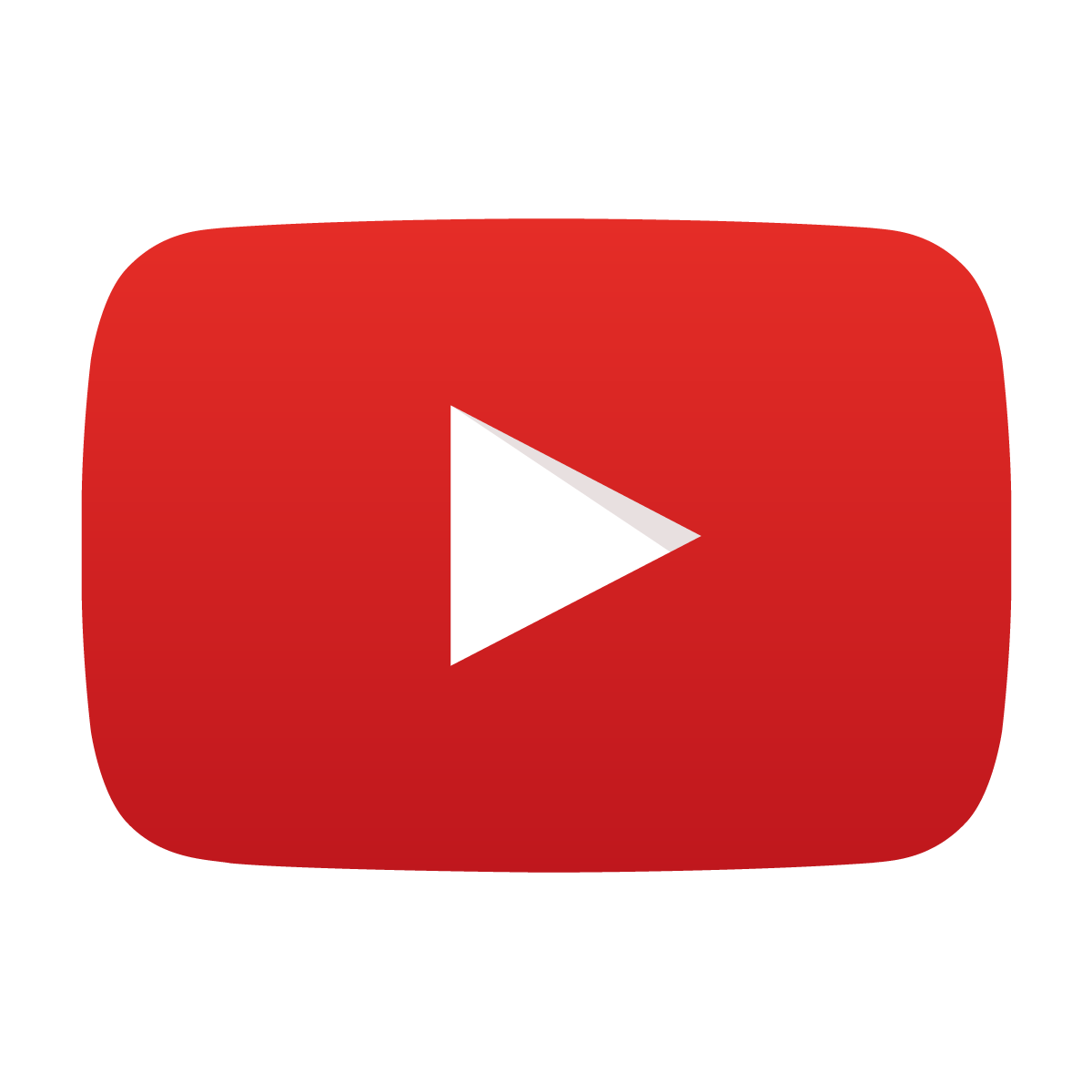}
    \hspace{0.3em}\texttt{Short Video}
  }
  } 

\begin{document}
\maketitle

\begin{abstract}
Mechanistic investigations of language models require coordination across task construction, circuit discovery, causal validation and representation analysis. Existing tools typically address these stages independently, making systematic comparison and reproducibility difficult. We introduce \toolname, an open-source toolkit that integrates these stages into one experimental workflow.  
Users can generate or import contrastive prompts, filter them for a model, discover candidate circuits with eight methods and evaluate them with benchmark metrics, reference circuits, hypothesis tests and four ablations. \toolname provides 43 predefined tasks with support for custom tasks. It stores each circuit with its faithfulness, evaluation prompts and settings, allowing results to be compared across tasks, model checkpoints and prompt framings. Component and representation analyses include direct logit attribution, the logit lens, attention-role profiling, activation patching, causal tracing, probing, intrinsic dimension and Hessian spectra. A subject--verb agreement case study on Pythia-14M illustrates how the workflow exposes changes in circuit overlap and held-out faithfulness across prompt framings.\toolname facilitates systematic and reproducible mechanistic investigations across models, tasks and training stages. \footnote{\toolname is released under the GPLv3 licence.\label{fn:trace_license}}
\end{abstract}

\section{Introduction}
\label{sec:introduction}
\begin{figure*}[t]
\centering
\includegraphics[width=\textwidth]{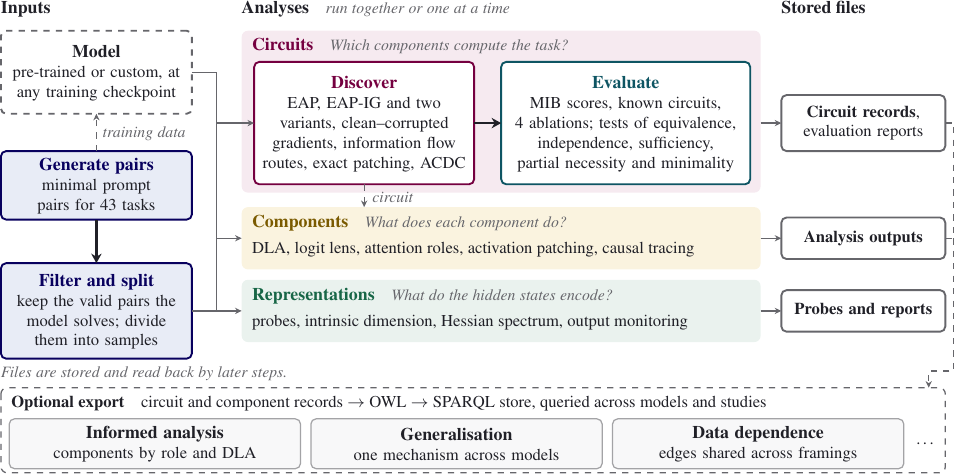}
\caption{The architecture of \toolname. A model and the prompt pairs filtered for it (left) feed three analyses, of circuits, components and representations, which run together or separately (middle). Their results are stored for later steps (right), and circuit and component records can be exported for queries across models and studies (bottom).}
\label{fig:overview}
\end{figure*}

Mechanistic interpretability (MI) studies how internal components contribute to a language model's behaviour and what they compute \citep{elhage2021framework}, and is pursued as a way to make models safer and more trustworthy \citep{bereska2024mechanistic}.
Many studies use controlled prompts that isolate one behaviour, often in pairs that differ only in the span relevant to the prediction \citep{wang2023ioi,hanna2023greaterthan}.
Such prompts can be used for different analyses.
Probing investigates what information the hidden states encode \citep{belinkov-2022-probing}.
Circuit discovery identifies the components and connections that contribute to the behaviour \citep{conmy2023acdc,syed-etal-2024-attribution}, and component-level analysis examines what each of them contributes, for example with the logit lens or activation patching \citep{nostalgebraist2020logitlens,zhang2024patching}.

Existing tools cover parts of such a study: TransformerLens, NNsight and pyvene facilitate interventions on model activations \citep{nanda2022transformerlens,fiotto-kaufman2025nnsight,wu-etal-2024-pyvene}, CircuitKIT integrates circuit discovery and evaluation \citep{seth2026circuitkit}, and TRACE tracks changes in model representations during training \citep{aljaafari-etal-2025-trace}.
Resources for validating results, such as shared benchmarks \citep{mueller2025mib}, models with known circuits \citep{gupta2024interpbench} and statistical hypothesis tests \citep{shi2024hypothesis}, are also released separately.
Connecting these stages, from task construction and model-specific prompt filtering to causal validation and later analyses, depends largely on manual, study-specific work.
As results can depend on the choice of prompts, analysis settings and evaluation method \citep[e.g.,][]{belinkov-2022-probing,miller2024metrics,meloux2025variance,rai2026datadriven}, such case-by-case implementations limit reproducibility and systematic comparison across tasks and models.

We present \toolname (\textbf{C}ircuit \textbf{I}nvestigation and \textbf{M}odel \textbf{A}nalysis), an open-source Python toolkit that integrates these stages into a single experimental workflow (Figure~\ref{fig:overview}).
It can be used on pre-trained models and on \textbf{custom models} trained with the toolkit, at every checkpoint of a training run.
\textbf{Data generation} provides 43 predefined tasks and filters their prompts for each model.
\textbf{Circuit discovery} implements eight methods, among them EAP-IG \citep{hanna2024faith} and ACDC \citep{conmy2023acdc}.
\textbf{Circuit evaluation} scores circuits with benchmark metrics, tests them statistically, measures their faithfulness under four ablations, and compares discovery methods on models with known circuits.
\textbf{Component analysis} examines individual components with five methods, from direct logit attribution to causal tracing.
\textbf{Representation analysis} characterises the hidden states through probing and intrinsic dimension, and the loss through its Hessian spectrum.
All outputs, including the filtered prompts, circuits, component profiles and trained probes, are saved for later evaluation and reuse.

With \toolname, users can run a complete study or any of its stages separately, and Table~\ref{tab:questions} (Appendix~\ref{sec:app-questions}) lists sample research questions it answers.
New tasks are added as a generator or a file of prompt pairs, and go through the same filtering, discovery and analyses as the predefined ones.
A saved circuit can be tested on held-out prompts or under another ablation without repeating its discovery, and every analysis can be repeated across task framings, models and training checkpoints to examine how far a finding generalises.
None of the existing tools we compare covers all of these functions (Table~\ref{tab:comparison} and Section~\ref{sec:related}).

\begin{table}[t]
\centering
\small
\setlength{\tabcolsep}{2.2pt}
\resizebox{\columnwidth}{!}{%
\begin{tabular}{@{}lcccccc@{}}
\toprule
Tool & Data & Circ. & Eval. & Comp. & Train & Custom \\
\midrule
TransformerLens & \some & \no & \no & \yes & \some & \yes \\
NNsight & \no & \no & \no & \some & \no & \no \\
pyvene & \some & \no & \no & \yes & \no & \no \\
LM Transparency Tool & \no & \some & \no & \yes & \no & \no \\
EAP-IG code & \some & \yes & \some & \no & \no & \no \\
Circuit-Tracer & \no & \yes & \no & \some & \no & \no \\
CircuitKIT & \some & \yes & \some & \some & \no & \no \\
TRACE & \some & \no & \no & \some & \yes & \yes \\
\midrule
\toolname & \yes & \yes & \yes & \yes & \yes & \yes \\
\bottomrule
\end{tabular}
}
\caption{Coverage of the stages of a mechanistic study: generation and per-model filtering of contrastive task prompts (\textit{Data}), circuit discovery (\textit{Circ.}), benchmark scores, comparison with known circuits and statistical tests of a circuit (\textit{Eval.}), component analyses such as direct logit attribution, the logit lens and causal tracing (\textit{Comp.}), analyses during training (\textit{Train}), and the definition and training of custom models (\textit{Custom}). \yes{} marks a built-in stage, \some{} a partial one or one left to user code, and \no{} a stage the tool does not cover.}
\label{tab:comparison}
\end{table}

\begin{figure*}[t]
\centering
\begin{minipage}[c]{4.15cm}\centering
\includegraphics{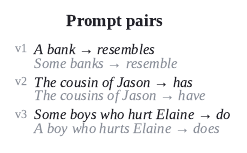}\\[2pt]
\includegraphics{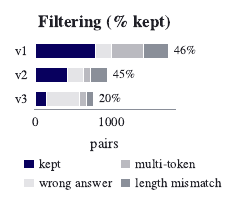}
\end{minipage}\hfill
\begin{minipage}[c]{3.8cm}\centering
\includegraphics{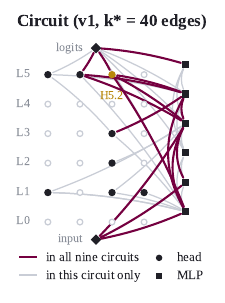}
\end{minipage}\hfill
\begin{minipage}[c]{4.45cm}\centering
\includegraphics{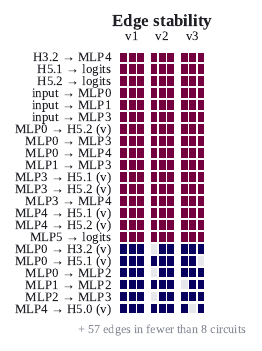}
\end{minipage}\hfill
\begin{minipage}[c]{3.4cm}\centering
\includegraphics{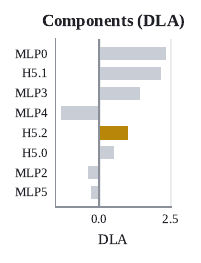}
\end{minipage}
\caption{SVA on Pythia-14M, each panel drawn by the toolkit. \emph{Prompt pairs}: one pair per framing, with the target and alternative. \emph{Filtering}: pairs kept and removed by each check. \emph{Circuit}: the 40 edges of the \texttt{v1} circuit at $k^{*}$. Maroon edges occur in all nine SVA circuits (three framings and three splits each). \emph{Edge stability}: columns show which circuits contain each edge found in at least eight. The 16 maroon edges form the shared core. \emph{Components}: DLA of the eight largest components of the \texttt{v1} circuit.}
\label{fig:sva}
\end{figure*}

\section{Modules}\label{sec:modules}
Given a model and a task, \toolname filters prompts the model predicts correctly, discovers and tests candidate circuits, and analyses their components and what they encode.
Each stage can run separately through the Python API or a command-line script (\texttt{python -m <package>.scripts.<name>}); the manual documents its options.
The modules can be run on pre-trained models and to checkpoints of models trained by \texttt{custom\_models}.
We illustrate each module on subject--verb agreement (SVA) with Pythia-14M \citep{biderman2023pythia}.

\subsection{Data generation}\label{sec:data-generation}
A minimal (or contrastive) pair consists of a clean prompt and a corrupted prompt, which differ only in the task-relevant span, and two continuations set at generation: the target for the clean prompt and the alternative for the corrupted one.
Patching requires both prompts; mean and zero ablation, direct logit attribution and the logit lens use only the clean prompt, while probes use any labelled texts.
\toolname provides pairs for 43 tasks.
It generates 14 of them, each in several framings (\texttt{v1}, \texttt{v2}, \texttt{v3}) that preserve the contrast and change the surface form: indirect object identification (IOI)~\citep{wang2023ioi}, greater-than~\citep{hanna2023greaterthan}, SVA from BLiMP~\citep{warstadt-etal-2020-blimp-benchmark}, factual recall of a city's country, continent and language from RAVEL~\citep{huang-etal-2024-ravel}, and binding of eight semantic roles~\citep{aljaafari-etal-2026-emergence}.
The other 29 are the syntactic suites of CausalGym \citep{arora-etal-2024-causalgym}, each in its original template.
It also writes the pairs of MIB's six circuit-track tasks for a model's tokenizer.

The pairs of a task and framing form a \emph{pool}.
A pool is filtered for a model, and a pair is kept when (i) its two prompts have the same number of tokens, which lets activations be patched position by position, (ii) the target and the alternative are single tokens, and (iii) the model prefers the target on the clean prompt and the alternative on the corrupted one.
Each condition can be relaxed, a coverage report records how many pairs each removes, and each filtered pool is split into disjoint sets of pairs, on which discovery can be repeated to measure the stability of a circuit \citep{meloux2025variance,rai2026datadriven}:
\begin{lstlisting}[language=Python]
pools = SVAVariantGenerator(
    SVAVariantConfig()).generate()
write_pool({"sva": pools}, "pools")
VariantFilter(VariantFilterConfig(
    model_name="EleutherAI/pythia-14m",
    pool_dir="pools",
    filtered_dir="filtered")).run()
split_model("pythia14m", SplitConfig(
    filtered_dir="filtered",
    out_dir="splits/{model}"))
\end{lstlisting}
The splits are written to \path{splits/pythia14m/sva_v1_s0.csv} to \path{sva_v3_s2.csv}.
For SVA, filtering keeps 46\%, 45\% and 20\% of the pairs of the three framings, the fewest for the relative clauses of \texttt{v3} (Figure~\ref{fig:sva}, \emph{Prompt pairs} and \emph{Filtering}).

\subsection{Circuit discovery}\label{sec:circuit-discovery}
The discovery module builds on the EAP-IG library, which MIB also uses, and identifies candidate circuits for a task.
\begin{itemize}
\setlength\itemsep{0pt}
\item \textbf{Methods.} Seven methods score every edge by its effect on the difference between the clean and the corrupted prompt: EAP~\citep{syed-etal-2024-attribution}, EAP-IG~\citep{hanna2024faith} with two variants, clean--corrupted gradients as implemented in MIB \citep{mueller2025mib}, information flow routes \citep{ferrando-voita-2024-information} and exact patching. ACDC~\citep{conmy2023acdc} removes edges whose replacement barely changes the behaviour.
\item \textbf{Faithfulness.} The share of the gap between the full model and the empty circuit that a circuit recovers, with the edges outside it patched, zeroed or set to their mean.
\item \textbf{Edge budget.} \texttt{CircuitDiscovery} finds the circuit of every split at several budgets, and \texttt{select\_kstar} picks the smallest budget $k^{*}$ at which the median faithfulness reaches a chosen threshold (0.5 by default).
\item \textbf{Records.} Each circuit is saved with its nodes, scored edges, faithfulness at every budget, prompts and discovery settings, ready to be compared, evaluated or exported.
\end{itemize}
\begin{lstlisting}[language=Python]
model = load_model("EleutherAI/pythia-14m")
cfg = DiscoveryConfig.for_model(
    "EleutherAI/pythia-14m",
    tasks=["SVA"],
    k_sweep=[5, 10, 20, 40, 100, 200],
    splits_dir="splits/{model}",
    out_dir="results/{model}")
CircuitDiscovery(cfg).run(model)
sel = select_kstar("results/pythia14m",
    out_dir="results/pythia14m-k{kstar}")
\end{lstlisting}
For SVA, the nine circuits reach a faithfulness of 0.63--0.82 at $k^{*} = 40$ and share more edges within a framing (Jaccard 0.68--0.73) than across framings (0.46--0.57); 16 edges, from the input through MLPs 0, 1, 3, 4 and 5 and heads 5.1 and 5.2 to the logits, are in all nine (Figure~\ref{fig:sva}, \emph{Circuit} and \emph{Edge stability}).

\subsection{Circuit evaluation}\label{sec:circuit-evaluation}
Four kinds of evaluation take a stored circuit or the edge scores of a method:
\begin{itemize}[leftmargin=*]
\setlength\itemsep{0pt}
\item \textbf{MIB scores} \citep{mueller2025mib} rate a discovery method over circuits of increasing size: CPR measures how much of the model's performance the circuits recover (higher is better), and CMD how far they deviate from it (lower is better).
\item \textbf{Known circuits.} InterpBench models have reference circuits \citep{gupta2024interpbench}. A discovery method is scored by how well it ranks their non-embedding edges above the rest (AUROC).
\item \textbf{Hypothesis tests} \citep{shi2024hypothesis} ask whether the circuit outscores the model on about half of the prompts (\emph{equivalence}), whether knocking it out leaves scores unrelated to the model's (\emph{independence}, an HSIC test), whether it is closer to the model than random circuits of its size (\emph{sufficiency}), whether knocking it out hurts more than knocking out such circuits (\emph{partial necessity}), and whether removing each of its edges changes its scores more than removing a randomly added one (\emph{minimality}).
\item \textbf{Ablation report.} Faithfulness under patching, zero, mean and per-position mean ablation, with its median, quartiles and worst prompt \citep{miller2024metrics}.
\end{itemize}
The selected circuit can be tested on a held-out split:
\begin{lstlisting}[language=Python]
graph = reconstruct_graph(model,
    f"{sel['out_dir']}/"
    "sva_v1_s0_results.json")
loader = PairDataset(
    "splits/pythia14m/sva_v1_s1.csv").to_dataloader(20)
tests = circuit_hypothesis_tests(model, graph,
    loader, HypothesisTestConfig())
report = ablation_report(model, graph, loader)
\end{lstlisting}
Sufficiency and partial necessity use 100 random circuits by default, each built by adding random paths from the input to the logits until it has at least as many edges as the tested circuit.
In the illustrated experiment, we test the 40-edge circuit of split \texttt{s0} of each SVA framing on the 50 pairs of split \texttt{s1}, with 50 random circuits.
All three pass sufficiency, and the independence test does not reject for any of them (HSIC $p = 0.13$--$0.30$), whereas none passes equivalence or partial necessity. Minimality flags 2, 9 and 10 of their 40 edges, respectively, as removable under its criterion.
Their faithfulness is 0.70--0.82 under patching, but ranges from $-0.21$ to $0.37$ under zero ablation and from $-0.10$ to $0.28$ under mean ablation.

\subsection{Component analysis}\label{sec:component-analysis}
Five analyses describe components at the prediction position:
\begin{itemize}[leftmargin=*]
\setlength\itemsep{0pt}
\item \textbf{Direct logit attribution} (DLA)~\citep{elhage2021framework} measures what a component's output adds to the target's logit (with \texttt{contrast}, to its difference from the alternative's) through the residual stream.
\item \textbf{The logit lens}~\citep{nostalgebraist2020logitlens} reads the residual stream after each layer.
\item \textbf{Attention-role profiles} sum the attention of each head over tokens labelled with roles shared by all tasks (e.g.\ subject, verb) or by one task (e.g.\ the subject's head noun and the attractor in SVA).
\item \textbf{Activation patching}~\citep{zhang2024patching} and \textbf{causal tracing}~\citep{meng2022rome} locate the layers, positions and heads where the behaviour is computed.
\end{itemize}
\begin{lstlisting}[language=Python]
cfs = compute_cfs(model, graph, load_examples(
    "splits/pythia14m/sva_v1_s0.csv"),
    model.tokenizer, task_family="SVA",
    logit_lens=True)
print(cfs.components["a5.h2"].dla_score)
\end{lstlisting}
For SVA, MLP 0 and head 5.1 raise the target's logit the most in the \texttt{v1} circuit, and MLP 4 lowers it (Figure~\ref{fig:sva}, \emph{Components}).
Head 5.2, which also raises it, sends 96\% of its attention from the final position to the subject's head noun, the token whose number the verb must agree with.

\subsection{Representation analysis and training dynamics}\label{sec:training-dynamics}
Four analyses, from TRACE~\citep{aljaafari-etal-2025-trace}, describe a model's representations and outputs:
\begin{itemize}[leftmargin=*]
\item \textbf{Probes}~\citep{belinkov-2022-probing} test what the hidden states encode, from linguistic categories to any labels the user supplies, at a chosen layer, hook and position.
\item \textbf{Intrinsic dimension}~\citep{facco2017twonn} estimates how many dimensions the hidden states of a layer occupy.
\item \textbf{The Hessian spectrum}~\citep{ghorbani2019hessian} describes the curvature of the loss.
\item \textbf{Output monitoring} scores the part of speech and semantic role of the predicted tokens.
\end{itemize}
For SVA, a linear probe on the last token decodes the subject's number with an accuracy of 0.51 at layer 0 and 0.93 at layer 5 of Pythia-14M (82 held-out prompts, majority class 0.50).

\paragraph{Extensibility.}
The modules exchange plain files: pools, splits, circuit records and analysis outputs in CSV and JSON.
A new task can be added through a generator configured by a dataclass or a file of pairs in the same format. Then, filtering, discovery and the analyses can be applied unchanged. A new role labeller can be registered for attention-role profiles.
Models are loaded through TransformerLens, which exposes the same hook points across the architectures it implements. Models outside it are left to future work.

\section{Evaluation}\label{sec:evaluation}
This section applies \toolname to models with known circuits, the MIB benchmark and the tasks of Section~\ref{sec:data-generation}.
The models and tasks are shown as examples; the same commands run on other TransformerLens models and on other predefined or custom tasks.

\begin{table}[t]
\centering
\small
\setlength{\tabcolsep}{3pt}
\begin{tabular}{@{}lccc@{}}
\toprule
Method & IOI & Tracr (75) & Tracr median \\
\midrule
EAP & 0.69 & 0.94 & 1.00 \\
EAP-IG & 0.64 & 0.97 & 1.00 \\
EAP-IG (different lengths) & 0.50 & 0.95 & 1.00 \\
EAP-IG (activations) & 0.45 & 0.97 & 1.00 \\
Clean--corrupted & 0.71 & 0.97 & 1.00 \\
Information flow routes & 0.39 & 0.76 & 0.78 \\
Exact patching & 0.74 & 0.98 & 1.00 \\
ACDC & 0.75 & 0.98 & 1.00 \\
\bottomrule
\end{tabular}
\caption{Edge AUROC against known circuits: InterpBench's IOI model (patching, 100 training pairs) and the mean and median over the 75 Tracr models whose known circuit has edges outside the embeddings (100 inputs each).}
\label{tab:interpbench}
\end{table}

\paragraph{Known circuits.}
InterpBench's Tracr models implement compiled RASP programs. \toolname loads 84 models with inputs generated by an InterpBench script. One model does not reproduce its targets, and eight others have no known non-embedding edge, leaving 75 for edge AUROC (Table~\ref{tab:interpbench}).
On these 75 models, the gradient methods reach median AUROC 1.00. Plain EAP trails EAP-IG on average (0.94 versus 0.97), while information flow routes, which use no task metric, score 0.76.
On the IOI model, whose known circuit has only seven edges, all methods score lower (0.39--0.75).

\paragraph{MIB on GPT-2 and Qwen2.5.}
\texttt{run\_mib} runs the full MIB setting \citep{mueller2025mib} with one command per method: 1,000 IOI attribution pairs, all MCQA pairs and the full validation split. On GPT-2 IOI, EAP-IG has the highest CPR (2.02) and EAP-IG on activations the lowest CMD (0.025) among the five methods tested.
On Qwen2.5-0.5B, EAP-IG reaches a CPR of 1.65 and a CMD of 0.016 on IOI, and 0.96 and 0.12 on MCQA.

\begin{figure}[t]
\centering
\begin{subfigure}[b]{0.49\linewidth}
\centering
\includegraphics{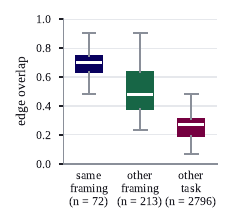}
\caption{Structure}
\label{fig:tasks-overlap}
\end{subfigure}\hfill
\begin{subfigure}[b]{0.49\linewidth}
\centering
\includegraphics{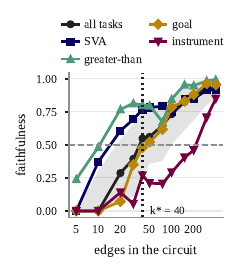}
\caption{Size}
\label{fig:tasks-size}
\end{subfigure}
\caption{Circuits of ten tasks on Pythia-14M. (a) Edges shared by two circuits of one framing, two framings or two tasks, at $k^{*} = 40$ (outliers not drawn). (b) Median faithfulness of four tasks, and the median and interquartile range over all 79 circuits, which set $k^{*}$.}
\label{fig:tasks}
\end{figure}

\paragraph{Generalisation across tasks.}
\toolname can be used to compare the circuits of different tasks to show what structure they share, how well they generalise and how many edges they need.
We showcase this on 79 Pythia-14M circuits across ten tasks: SVA, greater-than and eight semantic roles (Figure~\ref{fig:tasks}).

\textbf{Do circuits share structure?}
Circuits of one task and framing, found on different pairs, have median edge overlap 0.70 (Figure~\ref{fig:tasks-overlap}). The overlap falls to 0.48 between framings and to 0.27 between tasks, against 0.02 for random sets of 40 edges.
Of the 208 edges in these circuits, 11 occur in all ten tasks and 77 in only one: a small shared core with task-specific edges around it.

\textbf{Do circuits work on other prompts?}
Median faithfulness is 0.55 on the original pairs, 0.52 on new pairs of the same framing, 0.47 on another framing of the task and 0.12 on another task (Appendix~\ref{sec:app-tasks}).
Edge overlap falls across framings although held-out faithfulness remains similar. The edges shared across tasks do not yield strong cross-task transfer.

\textbf{How large is a circuit?}
SVA and greater-than reach a faithfulness of 0.5 with 20 edges and instrument with 300, a difference that one fixed budget would hide (Figure~\ref{fig:tasks-size}).
On GPT-2, the circuits of the 21 CausalGym suites that keep enough pairs after filtering reach a median of 0.57 at $k^{*} = 500$, 1.5\% of the model's edges.

\section{Related Work}
\label{sec:related}

\paragraph{Interpretability libraries.}
TransformerLens re-implements common architectures with a hook on every activation \citep{nanda2022transformerlens}, NNsight and nnterp wrap the original PyTorch models \citep{fiotto-kaufman2025nnsight,dumas2025nnterp}, and pyvene expresses interventions as serialisable configurations \citep{wu-etal-2024-pyvene}. Captum, Inseq and the LM Transparency Tool explain single predictions \citep{kokhlikyan2020captum,sarti-etal-2023-inseq,tufanov-etal-2024-lm}.
These libraries mainly facilitate access to activations, while \toolname builds on TransformerLens and connects task data, discovery and subsequent analyses.

\paragraph{Circuit discovery.}
ACDC \citep{conmy2023acdc}, EAP \citep{syed-etal-2024-attribution} and EAP-IG \citep{hanna2024faith} find circuits over model components, MIB compares such methods on shared datasets \citep{mueller2025mib}, and Circuit-Tracer builds attribution graphs over transcoder features \citep{ameisen2025circuit,hanna-etal-2025-circuit}.
Closest in aim, CircuitKIT integrates thirteen discovery algorithms with faithfulness diagnostics and applications such as pruning and editing \citep{seth2026circuitkit}. \toolname starts from prompts filtered for each model, extends to component analyses and training checkpoints, and saves each circuit with its prompts and settings.

\paragraph{Evaluating circuits.}
MIB scores circuits by faithfulness over fixed edge shares on shared tasks and models \citep{mueller2025mib}. InterpBench provides models with known circuits, extending Tracr's compiled programs \citep{gupta2024interpbench,lindner2023tracr}. \citet{shi2024hypothesis} express circuit claims as hypothesis tests, while \citet{miller2024metrics} show that faithfulness varies across ablations and prompts. CausalGym evaluates interventions on syntactic suites \citep{arora-etal-2024-causalgym}. \toolname combines these evaluations into the same workflow.

\paragraph{Data and training dynamics.}
Studies usually reuse the templates of the papers that introduced each task \citep{wang2023ioi,hanna2023greaterthan,finlayson-etal-2021-causal}, although circuits change with the prompt sample and phrasing \citep{meloux2025variance,rai2026datadriven}; \toolname generates each task in several framings and records how each model's pool was filtered.
TRACE tracks probes, intrinsic dimension and curvature during training \citep{aljaafari-etal-2025-trace}, and \citet{tigges2024consistent} follow circuits across Pythia checkpoints; \toolname applies both to the checkpoints of one training run.

\section{Conclusion}\label{sec:conclusion}
We presented \toolname, a toolkit that automates a mechanistic interpretability study from the generation of prompts to the evaluation of circuits and the analysis of components and representations, on pre-trained and custom models alike.
The results of every module are stored for later comparison and reuse, and each circuit is stored with the prompts and settings that produced it.
Its gradient-based methods recover the known circuits of InterpBench's Tracr models almost perfectly.
The release includes a manual and demonstration notebooks. New tasks can be added with no change to the other modules.

\section*{Limitations}
\toolname runs on models supported by TransformerLens, and the size of the model it can analyse is limited by the memory needed for the activations of the computational graph.
The generated tasks are template-based English prompts. Templates provide control over the contrast, but they cover a narrow range of language, and a circuit found on them need not describe the model's behaviour on natural text.
With every method, the circuits found depend on the corrupted prompts, the prompt sample and the edge budget \citep{hanna2024faith,meloux2025variance}; the toolkit makes these choices explicit but does not remove their effect.
The labels of the probes, output monitoring and attention-role profiles are generated from spaCy for the English pairs and include its parsing errors, and the custom models are small and trained on templated pools.
The toolkit downloads third-party data and models and does not redistribute them: CausalGym and MIB's IOI data (MIT), MIB's MCQA and ARC data and InterpBench's IOI model (Apache-2.0), InterpBench's Tracr models and BLiMP (CC~BY~4.0), and RAVEL (MIT); MIB's arithmetic data state no licence.

\bibliography{references}

\appendix
\renewcommand{\topfraction}{0.9}\renewcommand{\dbltopfraction}{0.9}
\renewcommand{\textfraction}{0.1}
\renewcommand{\floatpagefraction}{0.6}\renewcommand{\dblfloatpagefraction}{0.6}
\setcounter{topnumber}{3}\setcounter{dbltopnumber}{3}
\setlength{\aboverulesep}{0pt}\setlength{\belowrulesep}{0pt}
\setlength{\extrarowheight}{1.5pt}
\twocolumn[{%
\centering
\footnotesize
\setlength{\tabcolsep}{4pt}
\renewcommand{\arraystretch}{1.08}
\resizebox{\textwidth}{!}{%
\begin{tabular}{@{\hspace{4pt}}llll@{\hspace{4pt}}}
\toprule
\textbf{Question} & \textbf{Script or function} & \textbf{Output} & \textbf{Notebook} \\
\midrule
\rowcolor{hData}\multicolumn{4}{@{\hspace{4pt}}l@{\hspace{4pt}}}{\textbf{\textcolor[HTML]{08005E}{Data}}} \\
Can the model do the task, and on which prompts? & \texttt{filter\_variants} & pairs kept and removed by each check & \texttt{demo} \\
\rowcolor{hDisc}\multicolumn{4}{@{\hspace{4pt}}l@{\hspace{4pt}}}{\textbf{\textcolor[HTML]{750040}{Circuits}}} \\
Which edges produce the behaviour, and how many? & \texttt{discover}, \texttt{select\_kstar} & scored edges, faithfulness by size & \texttt{demo} \\
\rowcolor{gDisc}Is the circuit better than a random one of its size? & \texttt{test\_circuit} & sufficiency and four other tests & \texttt{demo} \\
Does its faithfulness depend on the ablation? & \texttt{test\_circuit} & faithfulness under each ablation & \texttt{demo} \\
\rowcolor{gDisc}Does it hold for new prompts, framings or tasks? & \texttt{transfer\_faithfulness}$^{\dagger}$ & faithfulness on each set of pairs & \texttt{demo\_full} \\
Which edges do several circuits share? & \texttt{shared\_edges}$^{\dagger}$ & the edges in all of them & \texttt{demo} \\
\rowcolor{gDisc}Does a new discovery method find better circuits? & \texttt{run\_mib} & CPR and CMD of its edge scores & \texttt{evaluation*} \\
Does a method recover circuits that are known? & \texttt{run\_interpbench} & edge AUROC for each model & \texttt{evaluation*} \\
\rowcolor{hComp}\multicolumn{4}{@{\hspace{4pt}}l@{\hspace{4pt}}}{\textbf{\textcolor[HTML]{8A6200}{Components}}} \\
What does each head or MLP add to the answer? & \texttt{compute\_cfs} & direct logit attribution & \texttt{demo} \\
\rowcolor{gComp}After which layer does the answer appear? & \texttt{compute\_cfs} & logit lens & \texttt{demo\_full} \\
Which tokens does each head attend to? & \texttt{compute\_cfs} & attention by token role & \texttt{demo} \\
\rowcolor{gComp}At which layer and token is the answer computed? & \texttt{patch} & effect of each layer, position or head & \texttt{demo\_full} \\
\rowcolor{hTrain}\multicolumn{4}{@{\hspace{4pt}}l@{\hspace{4pt}}}{\textbf{\textcolor[HTML]{176646}{Representations}}} \\
Do the hidden states encode a given property? & \texttt{probe\_labels} & probe accuracy by layer, for any labels & \texttt{evaluation*} \\
\rowcolor{gTrain}Which linguistic categories does each layer encode? & \texttt{train\_probes} & accuracy on parts of speech and roles & \texttt{training\_dynamics*} \\
How many dimensions do the hidden states occupy? & \texttt{IntrinsicDimensionAnalyzer}$^{\dagger}$ & intrinsic dimension by layer & \texttt{training\_dynamics*} \\
\rowcolor{gTrain}How curved is the loss around the weights? & \texttt{HessianAnalyzer}$^{\dagger}$ & largest Hessian eigenvalues & \texttt{training\_dynamics*} \\
Are the predicted words of the right category? & \texttt{OutputMonitor}$^{\dagger}$ & accuracy by part of speech and role & \texttt{training\_dynamics*} \\
\rowcolor{codebg}\multicolumn{4}{@{\hspace{4pt}}l@{\hspace{4pt}}}{\textbf{\textcolor[HTML]{202027}{Training and several models}}} \\
When does a circuit form during training? & \texttt{train}, \texttt{discover} & a circuit at every saved checkpoint & \texttt{custom\_models*} \\
\rowcolor{white}How do the representations change during training? & \texttt{train} & the analyses above at chosen steps & \texttt{custom\_models*} \\
Which heads matter in several models? & \texttt{export\_owl}, \texttt{query\_store} & heads by DLA or role, over all circuits & \texttt{export*} \\
\bottomrule
\end{tabular}}
\captionof{table}{Research questions answered by \toolname, the script or function that answers each one, and a notebook of the repository that runs it (\texttt{*}: \texttt{<name>\_check.ipynb}). Names marked $^{\dagger}$ are Python functions or classes. The others are scripts, run as \mbox{\texttt{python -m <package>.scripts.<name>}}.}
\label{tab:questions}
\vspace{1.5em}}]
\section{Research Questions Answered by \toolname}\label{sec:app-questions}
Table~\ref{tab:questions} reports pairs sample research questions with the script or function that answers them and a notebook that demonstrates it.

\section{Analyses Across Tasks}\label{sec:app-tasks}
\begin{figure}[t]
\centering
\begin{subfigure}[b]{0.52\linewidth}
\centering
\includegraphics{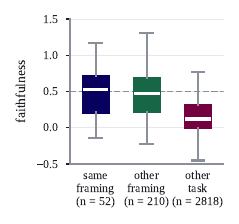}
\caption{Transfer}
\label{fig:tasks-transfer}
\end{subfigure}\hfill
\begin{subfigure}[b]{0.47\linewidth}
\centering
\includegraphics{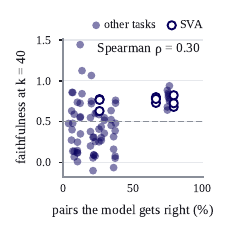}
\caption{Accuracy}
\label{fig:tasks-data}
\end{subfigure}
\caption{The circuits of Figure~\ref{fig:tasks} at $k^{*} = 40$. (a) Faithfulness on new pairs from the same framing, another framing or another task (outliers not drawn). (b) Faithfulness by share of valid pairs the model gets right.}
\label{fig:tasks-transfer-data}
\end{figure}
The functions of \texttt{discovery.compare} relate stored circuits across tasks, framings and splits. Figure~\ref{fig:tasks} applies them to the Pythia-14M circuits of the ten tasks for which the model gets at least 20 pairs of each framing right, with up to three splits per framing. 

\paragraph{Shared edges.}
Four edges are in at least half of the circuits of every task: input to MLP~0, MLP~0 to 1, MLP~1 to 3 and head 5.0 to the logits.

\paragraph{Transfer.}
\texttt{transfer\_faithfulness} runs the 56 circuits of the first two splits of each framing on the pairs of all these splits, with the edges outside the circuit patched (Figure~\ref{fig:tasks-transfer}).
Over the 30 circuits that reach a faithfulness of 0.5 on their original pairs, the median is 0.72 on new pairs of the same framing, 0.66 on another framing and 0.12 on another task.
Transfer between tasks is uneven: greater-than circuits recover nothing on any other task (medians up to 0.02), while time circuits reach 0.95 on path and 0.61 on beneficiary.

\paragraph{Size and accuracy.}
SVA and greater-than pass the faithfulness threshold by 20 edges and gain little after 40, goal passes it at 50, and instrument only at 300 (Figure~\ref{fig:tasks-size}).
The share of valid pairs that the model gets right ranges from 4\% to 79\% across tasks and framings and correlates weakly with faithfulness at $k^{*}$ (Spearman $\rho = 0.30$; Figure~\ref{fig:tasks-data}).

\end{document}